\documentclass[10pt,journal]{IEEEtran}
\usepackage{amsmath,amsfonts}
\usepackage{algorithmic}
\usepackage{algorithm}
\usepackage{array}
\usepackage[caption=false,font=normalsize,labelfont=sf,textfont=sf]{subfig}
\usepackage{textcomp}
\usepackage{stfloats}
\usepackage{url}
\usepackage{verbatim}
\usepackage{graphicx}
\usepackage{cite}
\usepackage{multirow}
\usepackage{booktabs}
\usepackage{hyperref}
\begin{document}

\title{Learning to Match Latent Features for Object-Level Scanpath Prediction}

\author{Shih-Yao Su, I-Han Cho, Ting-Wei Lai, and Jhih-Ciang Wu
\thanks{Shih-Yao Su, I-Han Cho, Ting-Wei Lai, and Jhih-Ciang Wu are with the Department of Computer Science and Information Engineering, National Taiwan Normal University, Taipei 116, Taiwan.}
\thanks{Corresponding author: Jhih-Ciang Wu (e-mail: jcwu@csie.ntnu.edu.tw).}
}

\markboth{Journal of \LaTeX\ Class Files,~Vol.~X, No.~X, August~2021}%
{Shell \MakeLowercase{\textit{et al.}}: A Sample Article Using IEEEtran.cls for IEEE Journals}


\maketitle

\begin{abstract}
Predicting human gaze scanpaths is essential for understanding visual attention and building interactive systems that can anticipate human behavior in target-driven visual search. Recent object-level scanpath models predict fixation sequences as ordered selections among candidate objects in a visual display. However, most existing methods select the next fixation by {\em directly mapping decoder representations} to object-wise probabilities, which leaves the latent representation of the intended next fixation implicit. This direct prediction paradigm leads to limited consideration of how each candidate object aligns with the current search context and spatial transition cues. To address this limitation, we propose a {\em predictive latent matching framework} for object-level scanpath prediction. Instead of directly predicting object probabilities, our method first generates candidate-wise latent fixation representations conditioned on the current scanpath context and positional feature queries. Each candidate is therefore explicitly represented as a possible future fixation before final object selection. A dedicated Reference Encoder provides stable candidate features as consistent anchors, and the next fixation is subsequently selected via feature matching between the predicted candidate representations and their corresponding reference features. To improve feature-space compatibility before matching, we further integrate a lightweight latent alignment module that refines the predicted representations with residual corrections. This formulation reframes scanpath prediction as a candidate-wise feature matching problem rather than a direct classification task. Extensive experiments on the Amazon Book Cover and Wine/Yogurt product-search benchmarks demonstrate that our method consistently achieves state-of-the-art results, validating the effectiveness of the proposed architecture.
\end{abstract}

\begin{IEEEkeywords}
Feature matching, Scanpath prediction, Visual search.
\end{IEEEkeywords}

\begin{figure*}[t]
    \centering
    \includegraphics[width=\textwidth]{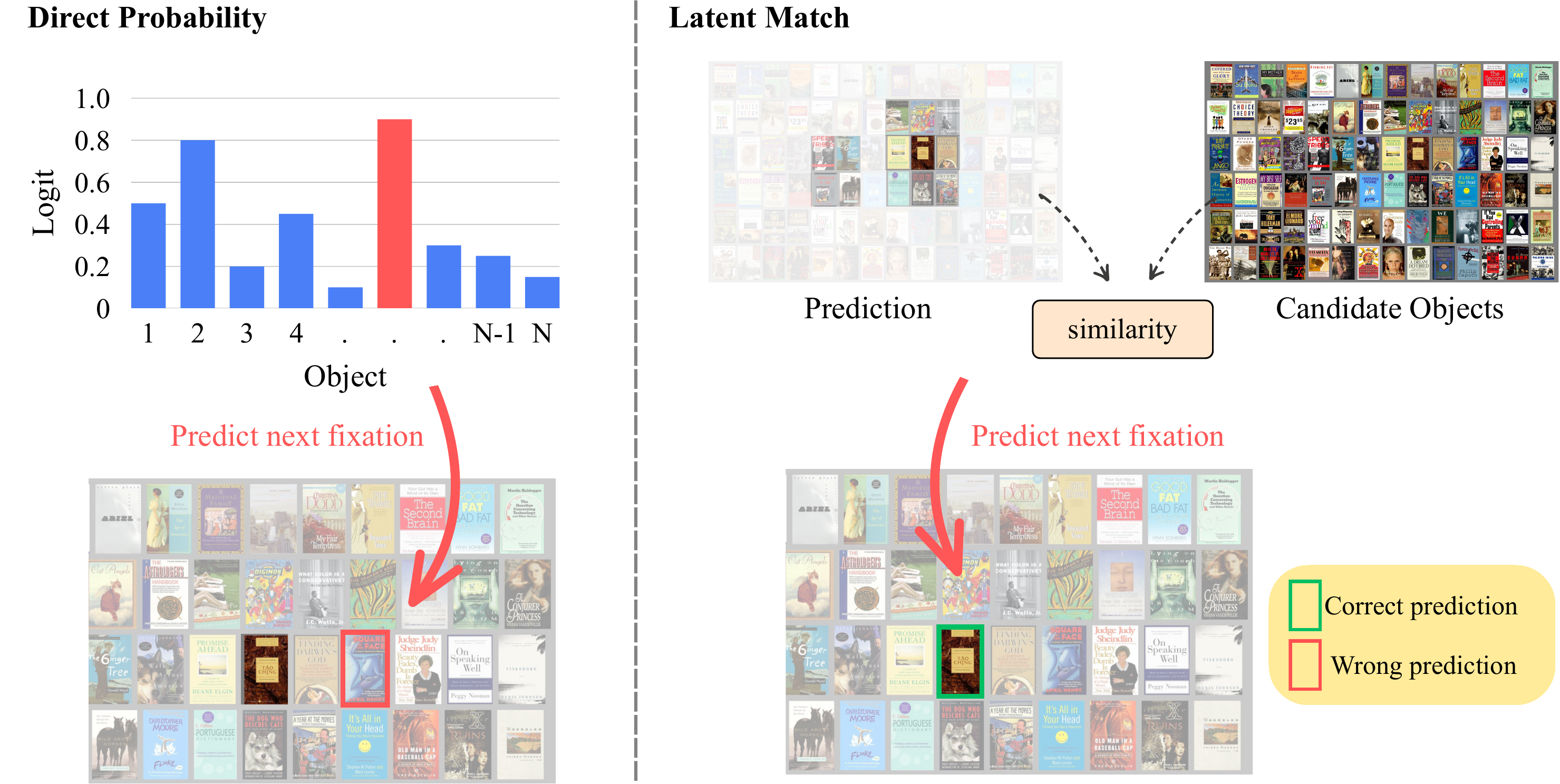}
    \caption{
    Comparison between previous object-level prediction and our predictive latent matching framework. Previous methods such as OAT directly map the decoder representation to object-wise probabilities and select the next fixation according to the highest predicted probability. In contrast, our method first predicts candidate-wise latent fixation representations and compares them with reference features through feature-space similarity. This illustrates the shift from direct probability prediction to latent representation matching for next-fixation selection.
    }
    \label{fig:Teaser}
\end{figure*}

\section{Introduction}
\noindent \IEEEPARstart{U}{nderstanding} and predicting human visual attention is a fundamental problem in computer vision and cognitive science, with applications in human-computer interaction, augmented and virtual reality (AR/VR)~\cite{Jourabloo_2022_CVPR,Suzuki_2022_CHI}, assistive systems~\cite{Mazzamuto_2025_CVPR}, cognitive robotics~\cite{qian2023gvgnet}, and visual marketing. Gaze information has also been exploited as an intention cue for synthesizing temporally coordinated hand-object interactions~\cite{tian2026gaze}. Related gaze analysis problems include point-of-gaze estimation and cross-domain gaze estimation~\cite{Dokania_2024_BMVC,Zhao_2025_BMVC,Hong_2025_BMVC}. Eye-movement representations have further been explored for subject- and group-level classification by integrating fixation behavior with global scene semantics~\cite{xia2026eye}. Scanpath prediction has been studied in both free-viewing and goal-directed settings~\cite{yang2020predicting,Mondal_2023_Gazeformer,fang2024oat}, and has recently been extended beyond conventional 2D images to radiology findings search and 3D CT interpretation~\cite{pham2025ct,pham2025gazesearch}, reinforcement-learned viewing behavior for 360$^\circ$ image quality assessment~\cite{wang2026rl}, and 3D scanpath forecasting in egocentric video~\cite{ryan2026forecasting}. A gaze scanpath reflects not only the visual appearance of objects, but also the global spatial layout, previous fixation history, and top-down search goals. Modeling gaze scanpaths is therefore important not only for understanding human cognition, but also for applications in visual layout optimization, such as user-interface design and web-page organization, where one aims to simulate how users visually navigate toward task-relevant targets in cluttered object or interface layouts.

Early scanpath prediction methods primarily model visual attention at the pixel or coordinate level, often by predicting saliency maps or continuous fixation locations~\cite{DeepGazeIII}. Recent transformer-based scanpath models have further improved sequence modeling and generalization across task settings~\cite{Mondal_2023_Gazeformer,yang2024unify,cartella2025modeling}. Other generative and temporal point process based approaches have expanded scanpath modeling beyond deterministic prediction by explicitly capturing uncertainty, temporal dynamics, and the inherent variability of human gaze behavior~\cite{wang2024scantd,d2025tpp}. Although these methods have achieved notable progress in free-viewing and goal-directed settings, they do not explicitly capture the object-centric nature of target-driven visual search. Object-level methods address this issue by representing a visual display as a set of candidate objects and predicting a sequence of fixated object indices. OAT~\cite{fang2024oat} extracts visual and positional descriptors for candidate objects and uses a Transformer encoder-decoder with an object-attention module to predict the next fixated object. Despite these advances, existing object-level models still predict the next fixation by directly mapping the decoder state to probabilities over candidate objects. While effective, this discriminative formulation leaves the latent representation of the intended next fixation within the candidate space implicit.

To address this limitation, we propose a predictive latent matching framework for object-level scanpath prediction. Instead of directly mapping decoder states to object probabilities, our method predicts candidate-wise latent features and selects the next fixation by matching them against stable candidate reference features. As illustrated in Fig.~\ref{fig:Teaser}, the Context Encoder and Decoder integrate scene context and fixation history to represent the current search state. The Recursive Object-level Gaze (ROG) module then combines this context with candidate positional features to predict spatially conditioned latent representations for next-fixation prediction. Using positional features as candidate queries allows spatial and transition cues to directly condition the predicted representations rather than merely augmenting the input object tokens. Within ROG, a lightweight Non-local Alignment (NLA) module calibrates the predicted features to reduce their discrepancy with the stable representations generated by a momentum-updated Reference Encoder. This design follows the principle of predictive latent representation learning and momentum-teacher frameworks, where stable target representations provide consistent reference anchors in the embedding space~\cite{assran2023self,grill2020bootstrap,he2020momentum,caron2021emerging}. Finally, feature matching uses these calibrated representations to determine the next fixation. In this way, our framework reformulates next-fixation prediction from direct candidate classification into latent representation prediction and matching.

We evaluate our method on two object-array visual search benchmarks, the Amazon Book Cover dataset~\cite{stauden2018visual} and the Wine/Yogurt product dataset. Compared with representative scanpath prediction methods, our framework achieves state-of-the-art results on both benchmarks, with clear improvements over OAT in sequence-level metrics. Our contributions are summarized as follows:
\begin{itemize}
    \item We introduce a formulation for object-level scanpath prediction, where each candidate object is a potential fixation in latent space, and the next fixation is chosen by matching predicted features to a stable reference feature.
    \item We propose a Recursive Object-level Gaze (ROG) module that uses positional feature queries and decoder context to generate candidate-wise latent features, enabling position-aware prediction of future gaze targets. The resulting representations are refined through latent calibration before being matched against stable reference features.
    \item We design a Non-local Alignment that applies KAN-based nonlinear transformations to calibrate predicted features before cosine matching with reference features. By improving feature compatibility, this alignment architecture supports more reliable latent-space gaze selection.
\end{itemize}

\section{Related Work}
\subsection{Pixel-level Scanpath Prediction and Saliency}
Early scanpath prediction methods model visual attention in a continuous spatial domain, often by predicting saliency maps or fixation probability distributions over image pixels \cite{hooshanfar2025dtfsal}. Such models have been particularly successful in free-viewing settings, where bottom-up image salience dominates fixation behavior. RINet~\cite{song2023rinet} explicitly models the relative importance of multiple salient regions through hierarchical local and global reasoning for fixation prediction. More recent deep models, such as DeepGaze III and DeepGaze3.5-VL~\cite{DeepGazeIII,agrawal2026deepgaze3}, incorporate image content and previous fixation history to predict the spatial distribution of subsequent fixations, capturing sequential dependencies beyond static saliency prediction. Transformer-based scanpath models have improved sequence modeling and generalization across task settings \cite{Mondal_2023_Gazeformer,yang2024unify,cartella2025modeling,verma2026scanformer}. Despite these advances, their prediction targets remain spatially grounded. As a result, these approaches still operate primarily in pixel or coordinate space, making it difficult to model object identity, target-distractor similarity, and object-level transition patterns in structured visual search. In contrast, our work operates over candidate objects and reformulates next-fixation prediction as latent feature prediction and matching rather than coordinate-level fixation estimation.
\subsection{Goal-directed Visual Search}
Goal-directed visual search differs from free-viewing because fixations are strongly influenced by top-down task goals. COCO-Search18 \cite{chen2021coco} enabled large-scale modeling of such behavior by collecting goal-directed fixations for multiple target categories. Building on this benchmark, IRL-based methods \cite{yang2020predicting} model visual search as a sequential decision-making problem and learn target-dependent reward functions. Later approaches adopt Transformer architectures~\cite{Mondal_2023_Gazeformer} and semantic target representations to improve scalability to unseen search targets. Related emerging directions include gaze-language modeling for explainable and zero-shot visual search, as well as personalized scanpath prediction~\cite{Mondal_2025_ICCV,xue2025few,chen2024beyond,chen2024gazexplain}. These methods demonstrate the importance of target-conditioned scanpath modeling, but they often rely on pixel-space fixation prediction or textual target descriptions. In structured product-search scenarios, target objects may share similar semantic categories but differ in their visual appearance, making fine-grained target representations particularly relevant. Accordingly, our setting uses image-defined target objects and directly models target-directed search over discrete object candidates.

\subsection{Object-level Scanpath Modeling}
Object-level scanpath modeling has been introduced to more explicitly capture the object-centric characteristics of target-driven visual search~\cite{fang2024oat}. Human gaze and learned model attention also tend to allocate greater attention to object-like things than to background stuff, suggesting an object-centric tendency in visual attention~\cite{kumar2025seeing}. A similar object-oriented perspective has recently been explored in gaze target estimation~\cite{mi2026multi}. Mi et al. introduce object-level semantic representations and reformulate gaze prediction from pixel-level regression into object discrimination and spatial localization. OAT \cite{fang2024oat} represents a search display as a set of candidate objects and predicts scanpaths as sequences of fixated object indices. By jointly integrating object appearance, target information, and distance-aware positional encodings, OAT directly models object-level transitions and avoids the ambiguity of mapping continuous fixation coordinates to candidate objects. However, OAT still predicts the next fixation by mapping decoder states to object-wise probabilities. This formulation leaves the intended fixation representation implicit. While we share the object-centric motivation, our work adopts a different formulation: instead of treating object selection as a direct classification problem, we predict candidate-wise latent fixation representations and select the next object through feature-space matching against candidate reference features.

\subsection{Joint-Embedding Predictive Architectures}
Joint-Embedding Predictive Architectures (JEPAs) learn representations by predicting target features in a shared latent space from a partial context, rather than reconstructing raw pixels or directly optimizing label supervision~\cite{assran2023self}. This principle was instantiated in I-JEPA for self-supervised image representation learning, where representations of masked target blocks are predicted from visible context blocks in latent space. Beyond static images, influential JEPA-style work such as V-JEPA~\cite{bardes2024revisiting} extends feature prediction to video representation learning, showing that visual models can be trained from video by predicting latent features without relying on pixel reconstruction, text supervision, negative samples, or human annotations. More recent extensions further explore JEPA-style prediction for generative latent modeling~\cite{chen2024djepa} and 3D perception~\cite{mcvay2025locate}, suggesting that latent-space prediction is particularly suitable when the desired output is better represented as a structured state than as a raw observation. Inspired by this principle, we formulate object-level scanpath prediction as iterative latent feature prediction, where the predicted fixation representation is trained to match a stable reference feature associated with each candidate object.
\subsection{KANs for Nonlinear Latent Calibration}
Kolmogorov-Arnold Networks (KANs) revisit neural function approximation by replacing fixed node activations and scalar linear weights in standard MLPs with learnable univariate functions defined on network edges, typically parameterized by splines \cite{liu2025kan}. This edge-based formulation improves expressivity and interpretability on small-scale function fitting and scientific modeling tasks, while the original work also notes that efficient training remains an important challenge. Surveys summarize the rapidly growing literature on this model family, including efficient variants, scientific applications, and hybrid integrations with convolutional, recurrent, and transformer-based architectures, while also highlighting computational challenges in high-dimensional and noisy regimes \cite{somvanshi2025surveykan}. Subsequent work has further explored how learnable nonlinear basis functions can be incorporated into modern vision architectures. Kolmogorov-Arnold Transformer (KAT) replaces Transformer MLP layers with edge-function layers and introduces rational basis functions, grouped parameter sharing, and variance-preserving initialization to address efficiency and scaling challenges \cite{yang2025kat}. U-KAN integrates similar nonlinear layers into a U-Net-style architecture for medical image segmentation and generation, suggesting that such modules can serve as expressive components in dense visual prediction pipelines \cite{li2025ukan}. Instead of relying on a conventional MLP to align predicted and reference feature distributions, we introduce a Non-local Alignment module that leverages advances in learnable nonlinear basis functions for latent-space calibration. This design enables fine-grained residual correction of candidate-wise predicted fixation features before cosine matching with stable reference features.

\section{Method}
\begin{figure*}[t]
    \centering
    \includegraphics[width=\textwidth]{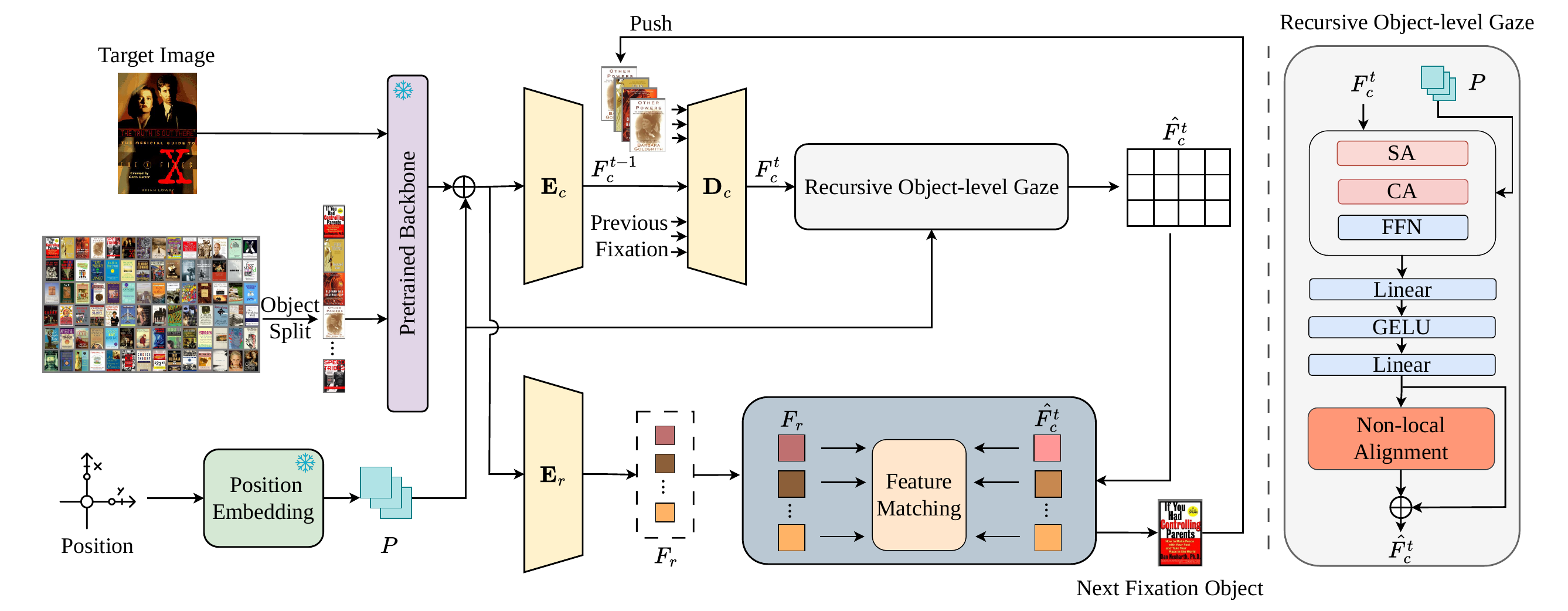}
    \caption{Overview of the proposed architecture. Given a target image $T$ and a search display $X$, we extract visual features and positional embeddings $P$ using an off-the-shelf pretrained backbone. The Context Encoder $\mathbf{E}_c$ and Decoder $\mathbf{D}_c$ integrate spatial context and past fixation history to produce context features $F_c^{t}$, while the Reference Encoder $\mathbf{E}_r$ generates stable reference features $F_r$ based on $X$. The Recursive Object-level Gaze (ROG) module engages $F_c^{t}$ and $P$ to predict spatially conditioned latent representations $\hat{F}_c^{t}$, calibrated via Non-local Alignment. Finally, the Feature Matching module compares $\hat{F}_c^{t}$ with $F_r$ to predict the next fixation, which is then recursively fed back for autoregressive prediction.}
 

    \label{fig:architecture}
\end{figure*}

\noindent\subsection{Problem Formulation}
We address the problem of object-level scanpath prediction for target-driven visual search in cluttered environments containing numerous visually similar objects. Formally, given a visual search display $X=\{x_i\}_{i=1}^{N}$ of $N$ candidate objects, represented as a dense 2D grid arranged in an $r \times c$ format, and a query target object $T$, the goal is to forecast the sequence of objects a human subject fixates on during the search. Let $Y=\{y_t\}_{t=1}^{L}$ denote the ground-truth human scanpath, where each fixation $y_t\in\{1,\dots,N, \texttt{<EOS>}\}$ corresponds to either one of the $N$ candidate objects or an end-of-scanpath token. In this setting, the objective is to model the conditional probability distribution of the object-level scanpath given the candidate search grid and the target. At each time step $t$, the model predicts the next-fixation logits $s_t\in\mathbb{R}^{N+1}$ over the $N$ candidate objects and the $\texttt{<EOS>}$ class. Aggregating the predictions across all time steps yields the joint logit matrix $S\in\mathbb{R}^{L\times(N+1)}$, where $L$ is the length of the prediction.

\subsection{Overall Architecture}
The core principle of our proposed framework is to decouple next-fixation selection from direct object-probability estimation, reformulating it as a joint latent feature prediction and feature-matching process. An overview of this architecture is conceptually depicted in Fig.~\ref{fig:architecture}. Specifically, given a dense search display and a target image, the model first extracts object-level visual embeddings for all candidate objects. These visual representations are fused with positional embeddings $P$ to form position-aware candidate tokens. To model dynamic context, the Context Encoder $\mathbf{E}_c$ captures the spatial relationships among all candidates. In contrast, the Context Decoder $\mathbf{D}_c$ sequentially integrates past visual fixations to produce the context feature $F_c^{t}$ at each time step $t$. Consequently, it summarizes the current search state conditioned on both the global scene layout and the accumulated search history.

Guided by the dynamic context, the Recursive Object-level Gaze (ROG) module takes $F_c^{t}$ and the positional features $P$ to predict candidate-wise, spatially-conditioned latent representations. Each predicted element explicitly characterizes a candidate object’s latent compatibility as a potential next fixation target. To align these predicted representations with the actual visual space, a Non-local Alignment (NLA) module within ROG calibrates them via nonlinear residual corrections, yielding refined latent features $\hat{F}^{t}_{c}$. In parallel, a Reference Encoder $\mathbf{E}_r$ generates stable reference features $F_r$ from the candidate tokens to provide consistent feature-space anchors. Finally, the Feature Matching module evaluates the cosine similarity between the calibrated predictions and the reference features $F_r$ to resolve the next-fixation probability distribution. The selected object is subsequently appended to the fixation history, recursively driving the autoregressive scanpath generation until a terminating $\texttt{<EOS>}$ token is yielded.

\paragraph{Object Representation}
Following previous work~\cite{fang2024oat}, we encode each candidate object by concatenating a CNN-derived visual descriptor with a distance-aware positional embedding. The embedding is computed from a 3D descriptor $(r_i,c_i,z_i)$, where $(r_i,c_i)$ denotes the row and column coordinates of candidate object $i$, and $z_i\in\{0,1\}$ serves as a target indicator that distinguishes the query target token from candidate-object tokens. The $N$ candidate-object tokens together with the query target token form the source sequence. We denote the learned positional features as $P$. Rather than serving solely as spatial attributes of the input tokens, these positional embeddings also provide candidate-specific queries for subsequent latent fixation prediction. Similarly, previously fixated objects are embedded using the same visual and positional embedding procedure to form the temporally ordered fixation history sequence, with a 1D temporal positional encoding to preserve fixation order.

\paragraph{Context Encoder-Decoder and Reference Encoder}
The Context Encoder $\mathbf{E}_c$ and Context Decoder $\mathbf{D}_c$ model the dynamic search context from candidate-object representations and fixation history. Specifically, $\mathbf{E}_c$ processes the candidate token sequence using self-attention to produce contextualized scene representations that capture target-distractor relationships, object-level interactions, and global spatial layout. Given the embedded fixation history, $\mathbf{D}_c$ cross-attends to the encoded scene representations and outputs the decoder context feature $F_c^{t}\in\mathbb{R}^{d}$ at each autoregressive prediction step, which summarizes the current search state conditioned on both the candidate display and previous fixations. At time step $t$, the decoder only attends to previously fixated objects through a causal mask, preventing information leakage from future fixations when forming $F_c^{t}$ during scanpath generation. The resulting context feature subsequently serves as the temporal conditioning signal for candidate-wise latent fixation prediction in the ROG module.

In parallel, the Reference Encoder $\mathbf{E}_r$ provides reference features for feature matching. It adopts the same architecture as the Context Encoder $\mathbf{E}_c$, while its parameters are updated exclusively through an exponential moving average of the corresponding online encoder parameters, without direct gradient updates. This momentum-based update allows the reference representations to evolve gradually as the online encoder is optimized. Given the same candidate tokens, $\mathbf{E}_r$ outputs stable reference features $F_r\in\mathbb{R}^{N\times d}$, where each $f_i\in\mathbb{R}^{d}$ serves as the reference feature for candidate object $i$ in the Feature Matching module. These features are treated as detached reference anchors during latent calibration and feature matching. This design is consistent with momentum-teacher representation learning frameworks, where a slowly updated target branch provides stable reference features for alignment~\cite{he2020momentum, grill2020bootstrap}. Consequently, the reference branch provides consistent candidate representations across autoregressive prediction steps, against which the context-dependent latent fixation features can be aligned and matched.

\subsection{Prediction and Feature Matching}

\paragraph{Recursive Object-level Gaze}
Instead of directly predicting object-wise probabilities from the decoder context, our framework first predicts candidate-wise spatially-conditioned latent representations. For each candidate object, its learned positional feature is used as a spatial query. We denote the positional features of all candidates as $P\in\mathbb{R}^{N\times d}$. Given the decoder context feature $F_c^{t}\in\mathbb{R}^{d}$ at time step $t$, we first predict an initial latent representation for each candidate under the current fixation history: 
\begin{equation}
\tilde{F}_c^{t}
=
\phi_{init}(P,F_c^{t}),
\end{equation}
where $\phi_{init}$ denotes the intermediate prediction stage of ROG before NLA. In practice, the context vector $F_c^{t}$ is spatially expanded to corresponding positional features and fused with the positional feature queries $P$. This produces one context-conditioned representation for each candidate object, allowing the predictor to predict features for all candidate objects in parallel. We denote the initial predicted representation of candidate $i$ at time step $t$ as $\tilde{f}_i^{t}\in\mathbb{R}^{d}$.

To make the predicted representations compatible with the stable candidate feature space, we apply Non-local Alignment for candidate-wise latent calibration. For each time step $t$ and candidate $i$, we compute the latent discrepancy between the predicted representation and the corresponding stable candidate feature:
\begin{equation}
d_i^{t}
=
\tilde{f}_i^{t}
-
{f}_i,
\end{equation}
where ${f}_i$ is the stable reference feature of candidate object $i$ produced by the Reference Encoder $\mathbf{E}_r$. The discrepancy is then processed by Non-local Alignment to produce a calibrated residual correction. The final predicted representation is obtained by adding this residual to the initial prediction, followed by a linear projection:

\begin{equation}
\hat{f}_i^{t}
=
\mathrm{Linear}
\left(
\tilde{f}_i^{t}
+
\gamma\delta(d_i^{t})
\right),
\end{equation}
where $\gamma$ is a learnable scale parameter. Non-local Alignment is applied independently to the representations of all candidate objects within the ROG module at each time step. Repeating this process over all time steps yields candidate-wise predicted representations $\hat{F}\in\mathbb{R}^{L\times N\times d}$.

\paragraph{Non-local Alignment} Although the initial prediction $\tilde{f}_i^{t}$ captures the current search context, it is generated from a decoder-conditioned latent space, whereas the reference feature $f_i$ is produced by the Reference Encoder and represents a stable candidate feature space. To improve their compatibility before cosine matching, we introduce Non-local Alignment, a lightweight residual calibration module inspired by KANs~\cite{liu2025kan}. For each candidate, we compute the discrepancy between the initial prediction and its corresponding stable reference feature. The gradients from the Feature Predictor and Non-local Alignment are not propagated into the Reference Encoder. Non-local Alignment maps this discrepancy to a residual correction using a linear base branch and a grid-based localized nonlinear branch: 
\begin{equation} 
\delta(d_i^{t})
= 
\mathrm{Linear}(d_i^{t}) 
+ 
\alpha 
\cdot 
\psi(d_i^{t}), 
\end{equation} 
where $d_i^{t}$ denotes the candidate-wise latent discrepancy and $\alpha$ controls the contribution of the nonlinear branch. $\psi(\cdot)$ implements a localized nonlinear basis expansion using Gaussian radial basis functions~\cite{li2024kolmogorov} defined over a compact set of grid points. Specifically, each feature dimension is normalized and evaluated against the grid points, and the resulting Gaussian basis responses are combined with learnable coefficients to produce fine nonlinear corrections. The resulting correction is added back to the initial prediction and passed through a linear projection to obtain the calibrated representation $\hat{f}_i^{t}$. The module is shared across candidates and applied independently to each candidate-specific discrepancy, enabling lightweight nonlinear calibration before feature matching.

\paragraph{Feature Matching}
After Non-local Alignment, the Feature Matching module predicts the next fixation by comparing each final predicted representation with its corresponding stable candidate feature. For candidate object $i$, the matching score is computed as
\begin{equation}
s_i^{t}
=
\beta\cdot
\cos
\left(
\hat{f}_i^{t},
f_i
\right),
\end{equation}
where $\beta$ is a learnable logit scale. Computing this score for all candidates yields spatial logits over the $N$ candidate objects. The resulting score reflects how well candidate $i$ matches the current search context as a possible next fixation.

To explicitly model scanpath termination, we introduce a learnable $\texttt{<EOS>}$ feature $f_{\texttt{<EOS>}}$ and compute an additional $\texttt{<EOS>}$ logit by measuring the cosine similarity between the decoder context feature $F_c^{t}$ and $f_{\texttt{<EOS>}}$, scaled by $\beta$. The spatial logits and the $\texttt{<EOS>}$ logit are concatenated to form the joint next-token prediction logits $s_t\in\mathbb{R}^{N+1}$.

Here, $f_i$ is the stable reference feature of candidate object $i$ produced by the Reference Encoder $\mathbf{E}_r$. By matching candidate-wise predicted representations $\hat{F}$ against the stable features $F_r$, the model transforms next-fixation prediction into a candidate-wise latent feature matching process.

\subsection{Training and Inference}

During training, the decoder input sequence is shifted by one step by prepending a beginning-of-sequence ($\texttt{<BOS>}$) token, and a causal attention mask is applied to prevent future information leakage. The primary objective is the standard sequence-level cross-entropy loss:
\begin{equation}
\mathcal{L}_{seq}
=
-
\sum_{t=1}^{L}
\log
p(y_t\mid y_{<t},X,T).\end{equation}

We further introduce a latent alignment loss inspired by joint-embedding predictive architectures~\cite{assran2023self}. This objective regularizes the predicted feature space by encouraging the calibrated representation of the ground-truth fixated object to align with its stable reference feature. For each valid ground-truth fixation $y_t$, we select the final predicted representation $\hat{f}_{y_t}^{t}$ and the corresponding stable reference feature $f_{y_t}$. The latent alignment loss is defined as
\begin{equation}
\mathcal{L}_{align}
=
1
-
\frac{1}{|\Omega|}
\sum_{t\in\Omega}
\cos
\left(
\hat{f}_{y_t}^{t},
f_{y_t}
\right),
\end{equation}
where $\Omega$ denotes the set of valid fixation steps, excluding padding and $\texttt{<EOS>}$ tokens. The $\texttt{<EOS>}$ step contributes only to $\mathcal{L}_{seq}$ and is excluded from $\mathcal{L}_{align}$ because it has no associated candidate reference feature. The ground-truth index $y_t$ is used only to index the positive feature pair for auxiliary supervision; it is not provided to the Recursive Object-level Gaze during candidate-wise prediction or inference.

The final objective combines the sequence prediction loss and the latent alignment loss:
\begin{equation}
\mathcal{L}_{total}
=
\mathcal{L}_{seq}
+
\lambda
\mathcal{L}_{align},
\end{equation}
where $\lambda$ is the latent alignment coefficient. To stabilize optimization and allow the Reference Encoder to provide reliable reference features, $\lambda$ is linearly warmed up during the first epochs until reaching its maximum value.

During inference, scanpaths are generated in an autoregressive manner from the $\texttt{<BOS>}$ token with the model iteratively computing the sequence logits $s_t\in\mathbb{R}^{N+1}$ based on the current search context. The next fixation is selected either greedily by choosing the largest logit, or stochastically by sampling from the softmax distribution over $s_t$. If a candidate object is selected, its token is appended to the fixation history, which is subsequently fed back into the decoder to condition the next prediction step. This iterative process continues until the $\texttt{<EOS>}$ token is predicted or a predefined maximum scanpath length is reached. The maximum-length constraint provides a stopping condition when the model does not predict the termination token within the allowed number of steps.

\section{Experiments}
We evaluate our method on object-level scanpath prediction for target-driven visual search. Given an image organized as a dense object array and a target object, the model predicts a sequence of fixated object indices and terminates the search with an $\texttt{<EOS>}$ token. We conduct experiments on two target-search datasets: Amazon Book Cover~\cite{stauden2018visual} and the Wine/Yogurt dataset~\cite{fang2024oat}. We compare our method with representative scanpath baselines and conduct ablation studies to analyze the contribution of the proposed components.

\subsection{Experimental Setup}

\paragraph{Datasets}
We evaluated our method on two object-array visual search benchmarks. The first benchmark is the Amazon Book Cover dataset, originally introduced by Sattar et al.~\cite{Sattar_2015_CVPR}. We use the extended and annotated version provided by Stauden et al.~\cite{stauden2018visual}, which contains 100 images of randomly shuffled $6 \times 14$ book cover arrays. Each image contains 84 candidate book covers, and fixation data were collected from approximately six participants per image while searching for a target book cover. The second benchmark is the Wine/Yogurt product dataset, which comprises two subsets: the Wine subset contains $2 \times 11$ product arrays, and the Yogurt subset contains $3 \times 9$ product arrays. For both benchmarks, each search image is associated with a single target object, and raw fixations are converted into object indices using bounding boxes around the candidate objects. The task is to generate a scanpath over object indices conditioned on the target object. Following OAT, we use an $8{:}1{:}1$ train/validation/test split. Each fixation coordinate is mapped to the candidate object whose bounding box contains the fixation point. If multiple consecutive fixations fall on the same object, we keep the repeated object indices rather than collapsing them. This allows the model to learn repeated attention and object-level refixation behavior observed in human scanpaths.

\paragraph{Compared Methods and Evaluation Metrics}
We compare our method with representative scanpath prediction baselines, including WTA~\cite{koch1985shifts,itti1998model}, IRL~\cite{yang2020predicting}, Gazeformer~\cite{Mondal_2023_Gazeformer}, HAT~\cite{yang2024unify}, and OAT~\cite{fang2024oat}. WTA is a conventional saliency-based method that sequentially selects fixation locations with the highest saliency while applying inhibition of return to avoid revisiting previously attended regions. IRL models visual search through a target-dependent reward function, whereas Gazeformer and HAT employ Transformer-based architectures for scanpath prediction. OAT further introduces an object-level Transformer specifically designed for visual search in densely arranged scenes. Except for HAT, all baseline results are adopted from OAT~\cite{fang2024oat}. Following the evaluation protocol of OAT, BLIP~\cite{li2022blip} is used to generate textual target descriptions for Gazeformer, while coordinate-based fixation predictions are mapped to candidate-object indices using object bounding boxes. We independently reproduce HAT and evaluate it on both benchmarks. Notably, both OAT and our method directly predict fixations at the object level. Recent studies have explored scanpath prediction from different perspectives, including diffusion-based gaze generation~\cite{cartella2025modeling}, few-shot personalization~\cite{xue2025few}, and peripheral vision modeling~\cite{zhang2025scanpath}. However, these methods have not reported results under the object-level evaluation protocol considered in this work. We therefore adopt the established OAT benchmark protocol to maintain consistency across the compared methods.

We evaluate predicted scanpath quality using three metrics. Fixation Edit Distance (FED)~\cite{Mondal_2023_Gazeformer} measures the edit distance between predicted and human scanpaths, where lower values indicate better performance. Sequence Score (SS)~\cite{yang2020predicting} measures sequence-level similarity between generated and human scanpaths, where higher values indicate better alignment. Additionally, we employ MultiMatch (MM)~\cite{dewhurst2012depends}, which evaluates scanpath similarity from multiple geometric perspectives. Since our task predicts object-level scanpaths without explicitly modeling fixation durations, we average vector, direction, length, and position scores as the MultiMatch score.

\paragraph{Implementation Details}
Our model was implemented in PyTorch Lightning and trained on a single NVIDIA RTX 5090 GPU. Our model uses a hidden dimension of $d=512$, 4 encoder layers, 4 decoder layers, 4 attention heads, and a feed-forward dimension of 512. Non-local Alignment uses grid-based nonlinear basis functions with a grid size of 8, and the Reference Encoder is updated with a momentum of 0.998. We train the model using Adam with a learning rate of $1 \times 10^{-4}$, and a dropout rate of 0.1. The model was trained for 500 epochs. During stochastic inference, we generate 100 scanpaths for each test sample and report the average metric over the generated scanpaths. 

\begin{table*}[t]
  \centering
  \caption{
    Performance on the Wine/Yogurt benchmark. Best results are in bold.
    \(\dagger\) denotes reproduced results.
  }
  \resizebox{0.9\linewidth}{!}{%
  \begin{tabular}{llccccccc}
    \toprule
    \multirow{2}{*}{Method}
    & \multirow{2}{*}{Venue}
    & \multirow{2}{*}{FED$\downarrow$}
    & \multirow{2}{*}{SS$\uparrow$}
    & \multicolumn{5}{c}{MultiMatch$\uparrow$} \\
    \cmidrule(lr){5-9}
    & & & & Vector & Direction & Length & Position & Average \\
    \midrule

    Random
    & --
    & 10.09 & 0.093
    & 0.866 & 0.593 & 0.802 & 0.687 & 0.737 \\

    Center
    & --
    & 9.98 & 0.119
    & 0.882 & 0.601 & 0.830 & 0.708 & 0.755 \\

    WTA~\cite{koch1985shifts,itti1998model}
    & TPAMI 1998
    & 10.05 & 0.097
    & 0.918 & 0.609 & 0.888 & 0.680 & 0.774 \\

    IRL~\cite{yang2020predicting}
    & CVPR 2020
    & 11.72 & 0.193
    & 0.881 & 0.645 & 0.830 & 0.744 & 0.775 \\

    Gazeformer~\cite{Mondal_2023_Gazeformer}
    & CVPR 2023
    & 7.69 & 0.177
    & \textbf{0.956} & 0.588 & 0.922 & 0.793 & 0.815 \\

    HAT$^{\dagger}$~\cite{yang2024unify}
    & CVPR 2024
    & 7.91 & 0.259
    & 0.924 & \textbf{0.650} & 0.901 & 0.797 & 0.818 \\

    OAT~\cite{fang2024oat}
    & ECCV 2024
    & 7.19 & 0.346
    & 0.942 & 0.603 & 0.922 & 0.820 & 0.822 \\

    \midrule

    \textbf{Ours}
    & --
    & \textbf{4.45}
    & \textbf{0.459}
    & 0.948
    & 0.608
    & \textbf{0.927}
    & \textbf{0.881}
    & \textbf{0.841} \\

    \bottomrule
  \end{tabular}
  }
  \label{tab:wy_results}
\end{table*}
\begin{table*}[t]
  \centering
  \caption{
    Performance on the Amazon Book Cover benchmark. Best results are in bold.
    \(\dagger\) denotes reproduced results.
  }
  \resizebox{0.9\linewidth}{!}{%
  \begin{tabular}{llccccccc}
    \toprule
    \multirow{2}{*}{Method}
    & \multirow{2}{*}{Venue}
    & \multirow{2}{*}{FED$\downarrow$}
    & \multirow{2}{*}{SS$\uparrow$}
    & \multicolumn{5}{c}{MultiMatch$\uparrow$} \\
    \cmidrule(lr){5-9}
    & & & & Vector & Direction & Length & Position & Average \\
    \midrule

    Random
    & --
    & 11.73 & 0.042
    & 0.846 & 0.603 & 0.786 & 0.675 & 0.727 \\

    Center
    & --
    & 11.73 & 0.059
    & 0.906 & 0.621 & 0.886 & 0.711 & 0.781 \\

    WTA~\cite{koch1985shifts,itti1998model}
    & TPAMI 1998
    & 11.60 & 0.056
    & 0.910 & 0.620 & 0.892 & 0.694 & 0.779 \\

    IRL~\cite{yang2020predicting}
    & CVPR 2020
    & 13.70 & 0.051
    & 0.861 & 0.641 & 0.809 & 0.731 & 0.761 \\

    Gazeformer~\cite{Mondal_2023_Gazeformer}
    & CVPR 2023
    & 8.65 & 0.098
    & 0.937 & 0.739 & 0.918 & 0.828 & 0.855 \\

    HAT$^{\dagger}$~\cite{yang2024unify}
    & CVPR 2024
    & 12.30 & 0.168
    & 0.932 & 0.662 & 0.923 & 0.776 & 0.823 \\

    OAT~\cite{fang2024oat}
    & ECCV 2024
    & 0.68 & 0.950
    & 0.978 & 0.916 & 0.972 & 0.964 & 0.958 \\

    \midrule

    \textbf{Ours}
    & --
    & \textbf{0.25}
    & \textbf{0.983}
    & \textbf{0.981}
    & \textbf{0.936}
    & \textbf{0.975}
    & \textbf{0.968}
    & \textbf{0.965} \\

    \bottomrule
  \end{tabular}
  }
  \label{tab:amazon_results}
\end{table*}

\subsection{Quantitative Comparison}

\paragraph{Wine/Yogurt Dataset}
Table~\ref{tab:wy_results} presents the quantitative results on the Wine/Yogurt benchmark. Our method achieves the best performance on most metrics. Compared with OAT, our method reduces FED by 38\% and increases SS by 32\%. It also obtains the highest MultiMatch length, position, and average scores, with the position score improving from 0.820 to 0.881. These results suggest that our method better captures both sequential and spatial organization of human fixations in dense product arrays. The gap between MultiMatch components and sequence-level metrics also highlights the importance of evaluating scanpaths from multiple perspectives. For example, Gazeformer achieves strong vector similarity, indicating that some local movement directions or amplitudes are geometrically plausible. However, its comparatively weaker FED and SS performance suggest that the generated object order misaligns with human fixation sequences. Overall, compared with these baselines, our method better balances sequence-level alignment and geometric similarity.

\paragraph{Amazon Book Cover Dataset}
Table~\ref{tab:amazon_results} summarizes the performance on the Amazon Book Cover. Our method achieves the best performance across all reported metrics. Compared with OAT, our method reduces FED by 63.2\% and improves SS by 3.5\%, showing that candidate-wise latent feature prediction and matching remain effective in a larger search space with 84 candidate objects. Our method also obtains the highest scores across all MultiMatch components. Although the absolute gains over OAT are smaller than those on the Wine/Yogurt benchmark, the average MultiMatch score still improves from 0.958 to 0.965. This suggests that our method better matches human scanpaths in both sequence-level structure and geometric consistency.

\subsection{Ablation Study}

We conduct a series of ablation studies on the Wine/Yogurt and Amazon Book Cover benchmarks to examine the contributions of the main components in our framework. Specifically, we first evaluate the individual and joint effects of the positional feature queries and Non-local Alignment (NLA), then investigate the use of KAN within the NLA module, and finally analyze the effect of the latent alignment objective $\mathcal{L}_{align}$.

\paragraph{Component Ablation}
We conduct ablations on the Wine/Yogurt and Amazon Book Cover benchmarks to evaluate the individual and joint contributions of the positional feature queries (Pos) and the Non-local Alignment (NLA). The ablation results are summarized in Table~\ref{tab:ablation_results}. The baseline model (Group 1) retains the overall latent matching framework but removes both the explicit position-conditioned queries and the Non-local Alignment module. Thus, it evaluates whether the proposed components improve the base representation matching formulation. Relying solely on the base feature matching module, it achieves the weakest performance on both datasets, with an FED of 7.94 and an SS of 0.18 on the Wine/Yogurt dataset, and an FED of 2.14 and an SS of 0.782 on the Amazon Book Cover dataset. Adding only the Pos (Group 2) improves performance. On the Wine/Yogurt dataset, it reduces the FED by approximately 35\% to 5.15, while the SS increases to 0.417. A similar trend is observed on the Amazon Book Cover dataset, where FED drops to 1.62 and SS improves to 0.911. This result suggests that spatially conditioning candidate prediction provides useful structural information for modeling transitions in dense object arrays. Using only Non-local Alignment (Group 3) also improves over the baseline, achieving a FED of 5.66 and an SS of 0.362 on the Wine/Yogurt dataset. On the Amazon Book Cover dataset, the FED is reduced to 1.88 and SS improves to 0.824. These results show that candidate-wise latent calibration refines predicted features before similarity-based selection. The full model (Group 4), combining Pos and Non-local Alignment, achieves the best performance, reducing FED to 4.45 and improving SS to 0.459 on Wine/Yogurt. On the Amazon Book Cover dataset, the model achieves strong performance, with FED 0.25 and SS 0.983. The improvements over either component alone suggest that the two modules are complementary: Pos provides spatial grounding for candidate-wise prediction, while Non-local Alignment refines and aligns predicted features with the reference feature space.

\begin{table}[t]
  \caption{Ablation study on the Wine/Yogurt and Amazon Book Cover benchmarks. Pos denotes the positional feature query, while NLA denotes Non-local Alignment.}
  \centering
  \resizebox{\columnwidth}{!}{
    \begin{tabular}{ccccccc}
      \toprule
      \multirow{2}{*}{Group}
      & \multirow{2}{*}{Pos}
      & \multirow{2}{*}{NLA}
      & \multicolumn{2}{c}{Wine/Yogurt}
      & \multicolumn{2}{c}{Amazon Book Cover} \\
      \cmidrule(lr){4-5} \cmidrule(lr){6-7}
      &
      &
      & FED$\downarrow$
      & SS$\uparrow$
      & FED$\downarrow$
      & SS$\uparrow$ \\
      \midrule
      1 &            &            & 7.94          & 0.180          & 2.14          & 0.782 \\
      2 & \checkmark &            & 5.15          & 0.417          & 1.62          & 0.911 \\
      3 &            & \checkmark & 5.66          & 0.362          & 1.88          & 0.824 \\
      4 & \checkmark & \checkmark & \textbf{4.45} & \textbf{0.459} & \textbf{0.25} & \textbf{0.983} \\
      \bottomrule
    \end{tabular}
  }
  \label{tab:ablation_results}
\end{table}
\begin{table}[t]
  \caption{Comparison of standard MLP and KAN-based alignment modules in terms of prediction performance and computational cost.}
  \centering
  \resizebox{\linewidth}{!}{
    \begin{tabular}{lcccccc}
      \toprule
      \multirow{2}{*}{Alignment}
      & \multirow{2}{*}{Params.}
      & \multirow{2}{*}{Time/Epoch (s)}
      & \multicolumn{2}{c}{Wine/Yogurt}
      & \multicolumn{2}{c}{Amazon Book Cover} \\
      \cmidrule(lr){4-5} \cmidrule(lr){6-7}
      &
      &
      & FED$\downarrow$
      & SS$\uparrow$
      & FED$\downarrow$
      & SS$\uparrow$ \\
      \midrule
      MLP
      & 34.8M
      & 25.31s
      & 4.85
      & 0.440
      & 0.30
      & 0.981 \\

      \textbf{KAN}~\cite{liu2025kan}
      & 36.6M
      & 27.46s
      & \textbf{4.45}
      & \textbf{0.459}
      & \textbf{0.25}
      & \textbf{0.983} \\
      \bottomrule
    \end{tabular}
  }
  \label{tab:mlp_ablation}
\end{table}

\begin{table}[t]
  \caption{Ablation study of the latent alignment loss.}
  \centering
  \resizebox{\linewidth}{!}{
    \begin{tabular}{lcccc}
      \toprule
      \multirow{2}{*}{Module}
      & \multicolumn{2}{c}{Wine/Yogurt}
      & \multicolumn{2}{c}{Amazon Book Cover} \\
      \cmidrule(lr){2-3} \cmidrule(lr){4-5}
      &
      FED$\downarrow$
      & SS$\uparrow$
      & FED$\downarrow$
      & SS$\uparrow$ \\
      \midrule

      w/o $\mathcal{L}_{align}$
      & 4.62
      & 0.435
      & 0.97
      & 0.911 \\

      w/ $\mathcal{L}_{align}$
      & \textbf{4.45}
      & \textbf{0.459}
      & \textbf{0.25}
      & \textbf{0.983} \\

      \bottomrule
    \end{tabular}
 }
  \label{tab:align_ablation}
\end{table}
\paragraph{Effectiveness of the KAN within NLA}
To validate the design of our NLA module, we evaluate its core latent calibration mechanism by replacing the proposed KAN component with a standard Multi-Layer Perceptron (MLP). As shown in Table~\ref{tab:mlp_ablation}, using an MLP for discrepancy mapping within NLA yields a FED of 4.85 and an SS of 0.440 on the Wine/Yogurt dataset, while KAN achieves a lower FED and a higher SS. This comparison demonstrates that standard MLP projections struggle to bridge the complex spatial-semantic gap between the dynamic predicted features and the stable reference anchors. Instead, the localized basis functions of the KAN within NLA module provide much finer-grained nonlinear residual corrections. KAN introduces only 1.8M additional parameters and 2.15s of training time per epoch, indicating only a modest training overhead.

\paragraph{Effect of $\mathcal{L}_{align}$ Loss Function}
As shown in Table~\ref{tab:align_ablation}, introducing the latent alignment loss $\mathcal{L}_{align}$ consistently improves performance on both benchmarks, reducing FED from 4.62 to 4.45 and increasing SS from 0.435 to 0.459 on Wine/Yogurt. The improvement is more pronounced on Amazon Book Cover, where FED decreases from 0.97 to 0.25 and SS increases from 0.911 to 0.983. The simultaneous improvements in FED and SS suggest that the alignment objective benefits both fixation-order accuracy and overall sequence similarity. These results suggest that aligning the predicted latent representation toward the reference feature space promotes closer feature correspondence of similarity-based matching, with particularly large benefits in the more densely populated candidate space of Amazon Book Cover.

\subsection{Experiments with Random Seeds}
To further assess the performance stability of our method under different random initializations, we conducted additional experiments using three random seeds. The results are reported as mean $\pm$ standard deviation across the three independent training runs. On the Amazon Book Cover dataset, our method achieves an SS of $0.9780 \pm 0.0075$ and an FED of $0.3185 \pm 0.1295$. On the Wine/Yogurt dataset, it achieves an SS of $0.4516 \pm 0.0070$ and an FED of $4.7004 \pm 0.2360$. Despite the relatively small test set and the strong performance observed in the main experiments, the mean results remain better than the reported baseline performance, indicating that the performance gains are stable across different random initializations.

\begin{figure*}[t]
    \centering
    \includegraphics[width=0.9\linewidth]{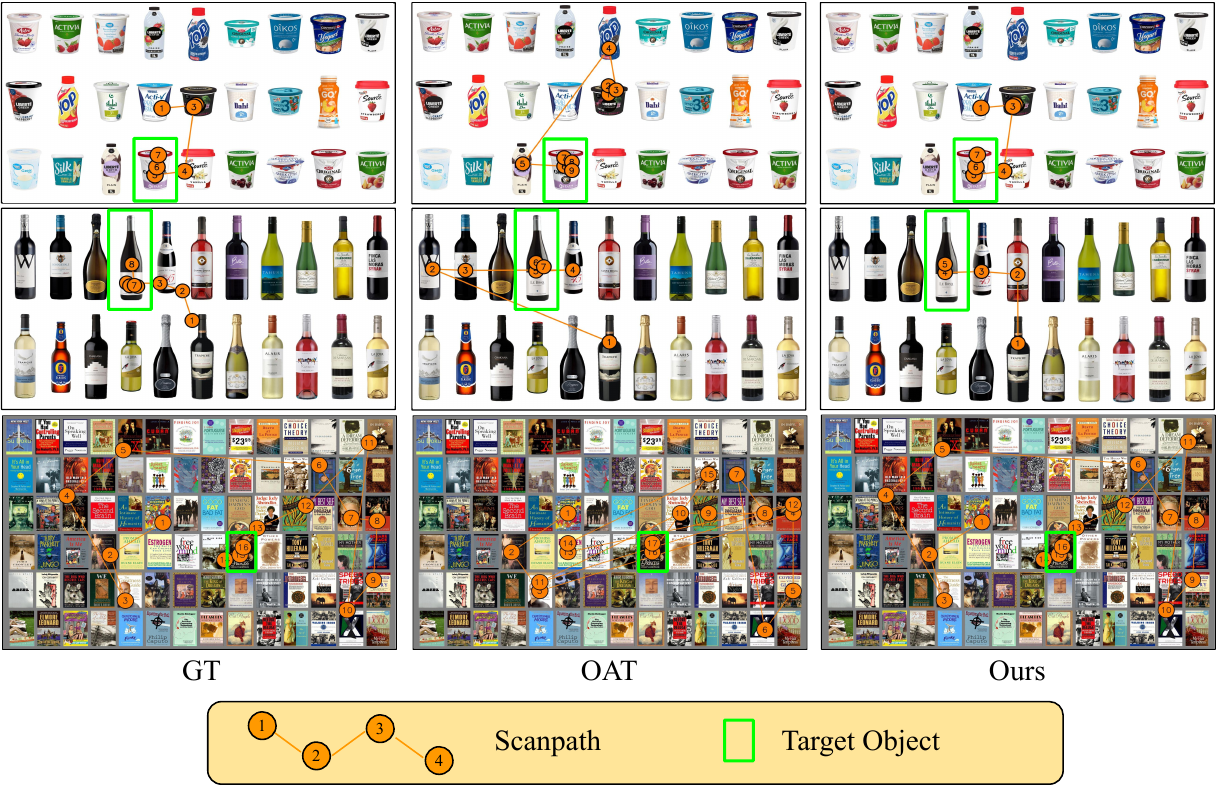}
    \caption{Qualitative comparison on the Yogurt, Wine, and Amazon Book Cover datasets (top to bottom rows). From left to right, each row displays the ground-truth human scanpath, the predictions generated by OAT~\cite{fang2024oat}, and our proposed model, with numbered markers and arrows indicating the chronological sequence of fixations. The green box indicates the target object.}
    \label{fig:visualization}
\end{figure*}
\subsection{Qualitative Comparison}

To qualitatively assess the generated scanpaths, we compare human ground-truth scanpaths, OAT, and our method. As shown in Fig.~\ref{fig:visualization}, we visualize examples from the Yogurt, Wine, and Amazon Book Cover benchmarks. The green bounding box indicates the target object, and the numbered markers denote the fixation order. These examples allow us to examine whether the predicted scanpaths follow target-directed search behavior and whether the fixation sequence progresses in a spatially plausible manner. The visualizations show that OAT can generate reasonable object-level scanpaths, but its predicted fixations may deviate from the human trajectory or attend to distractor objects before approaching the target.  In contrast, our method produces scanpaths that are more closely aligned with the ground-truth fixation patterns across different object-array layouts. In the Yogurt and Wine examples, our predicted fixations move toward the target region with fewer additional intermediate transitions. In the Amazon example, where the search space contains more candidate objects, our method follows a trajectory that more closely resembles the human fixation trajectory. These illustrative observations suggest that predictive feature matching yields target-directed, spatially consistent scanpaths.

\section{Conclusion}
We proposed a predictive latent matching framework for object-level scanpath prediction in target-driven visual search. Rather than directly mapping decoder states to object-wise probabilities, our ROG module predicts candidate-wise latent fixation representations, which are subsequently compared with stable reference features through cosine matching to determine the next fixation. ROG incorporates positional and transition cues through candidate-wise positional queries, while the NLA module calibrates predicted representations before feature matching. Our method achieves consistent improvements over existing methods on both Amazon Book Cover and Wine/Yogurt benchmarks. Overall, these results suggest that candidate-wise latent prediction and feature-space matching provide an effective direction for modeling human visual search behavior in dense object environments.

\bibliographystyle{IEEEtran}
\bibliography{scanpath}

\end{document}